\documentclass[11pt,letterpaper]{article}
\usepackage[T1]{fontenc}
\usepackage[utf8]{inputenc}
\usepackage{lmodern}
\usepackage[margin=1in]{geometry}
\usepackage{microtype}
\usepackage{amsmath,amssymb,amsthm}
\usepackage{booktabs,array,adjustbox}
\usepackage{placeins}
\usepackage{graphicx,xcolor}
\DeclareRobustCommand{\revise}[1]{{\color{blue}#1}}
\usepackage{tikz}
\usetikzlibrary{arrows.meta,positioning}
\usepackage[font=small,labelfont=bf]{caption}
\usepackage[numbers,sort&compress]{natbib}
\usepackage{xurl}
\definecolor{linkblue}{RGB}{36,76,118}
\usepackage[colorlinks,allcolors=linkblue,breaklinks]{hyperref}
\newtheorem{theorem}{Theorem}
\newtheorem{lemma}{Lemma}
\newtheorem{proposition}{Proposition}

\title{Learned Handed Frames for Chirality-Aware Equivariant Molecular Diffusion}
\author{%
  Chengyi Zhang\thanks{Equal contribution.}\quad
  Xuanxi Zhang\footnotemark[1]\thanks{Corresponding author.}\quad
  Weizhou Wang
}
\date{}
\hypersetup{
  pdftitle={Learned Handed Frames for Chirality-Aware Equivariant Molecular Diffusion},
  pdfauthor={Chengyi Zhang, Xuanxi Zhang, Weizhou Wang}
}

\begin{document}
\maketitle

\begin{abstract}
Equivariant diffusion models are widely used to generate three-dimensional molecular structures because they respect the rotational symmetry of molecular geometry. Two properties of chiral molecules remain difficult for them: the relative configuration of stereocenters, which sparse message passing struggles to keep consistent across a structure, and the enantiomeric ratio, which reflection-equivariant generation with reflection-invariant inputs forces to be racemic. We introduce learned handed frames (LHF), which condition an equivariant denoiser on a learned right-handed orthonormal frame represented by three ordered auxiliary nodes connected to every atom. The frame lets reflection-equivariant backbones respond to handedness and adds two-hop paths between atoms, while the backbone, its edge rule, and its diffusion objective stay unchanged. A linear-time encoder learns the frame from clean conformations jointly with the denoiser. Generation fixes the frame to the identity without evaluating the encoder, which preserves the data distribution of every rotation-invariant observable. On Chignolin with 30\% of conformations reflected into the D-enantiomer, LHF improves homochirality and geometric validity over edge-matched controls for all five backbones tested. For EGNN, the homochiral fraction rises from 45.6\% to 85.2\% and validity from 12.0\% to 70.3\%. All LHF models give L fractions of 67.3--70.6\% among homochiral samples against a 70\% target, whereas the reflection-equivariant baselines are nearly racemic.
\end{abstract}

\section{Introduction}
\label{sec:introduction}

Diffusion and flow-based models have shown strong results in molecular generation. Molecular geometry is unchanged by translations and proper rotations, motivating equivariant architectures for coordinate modeling. For example, EDM~\citep{edm} uses EGNN~\citep{egnn} to improve molecular stability and validity relative to its non-equivariant baseline.

These improvements in stability and validity leave open how well a model reproduces the relative configuration of stereocenters within a molecule and the enantiomeric ratio of mirror-related forms. These requirements expose two distinct challenges for equivariant graph neural networks. First, getting the relative configuration of distant stereocenters right requires communication across the molecular graph. Fully connected message passing provides direct interactions between all atom pairs but incurs quadratic cost in backbones such as EGNN~\citep{egnn,fastegnn}. Sparse local graphs reduce this cost by restricting interactions, for example through distance cutoffs~\citep{painn,equiformer}, but can limit global communication and contribute to oversquashing~\citep{oversquashing}. In our experiments, sparse equivariant denoisers produce diastereomeric errors, in which some distant stereocenters are inverted relative to the others.

Second, reflection symmetry constrains the enantiomeric ratio. An $O(3)$-equivariant denoiser, a reflection-invariant prior and conditioning, and an equivariant sampler together assign equal probabilities to mirror-related events~\citep{fmg}. Molecular distributions invariant under proper rotations can have unequal enantiomer populations. Modeling such distributions therefore requires a generation process that can respond to handedness.

We propose learned handed frames (LHF), which condition standard equivariant denoising backbones on a learned right-handed orthonormal reference frame without architectural changes. The frame is represented by three ordered auxiliary nodes connected to every atom, enabling reflection-sensitive predictions while preserving equivariance under joint proper rotations of the atoms and frame. Auxiliary hidden states aggregate and redistribute atom features, creating two-hop communication paths between atoms. An encoder learns the frame from clean conformations jointly with the denoiser, retaining the base diffusion target and weighting, while generation uses the identity frame without evaluating the encoder.

We test LHF on Chignolin, a ten-residue peptide with nine $\alpha$-carbon stereocenters, after reflecting 30\% of its molecular dynamics snapshots, which turns the native all-L peptide into its all-D enantiomer. A generated conformation is homochiral when all nine stereocenters share one configuration, either all L or all D; any mixture is a heterochiral diastereomer. A good model must therefore generate homochiral samples and also reproduce the 70:30 enantiomeric ratio between L and D. Our contributions are as follows.

\begin{itemize}
\item \textbf{A plug-in frame-conditioning module.} LHF supplies a learned right-handed frame to an equivariant backbone through three auxiliary nodes. The backbone, its edge rule, and the diffusion objective stay unchanged. LHF adds three nodes, $6N+6$ directed edges, and a linear-time encoder that is used only during training. We apply it without architectural changes to five backbones, EGNN, PaiNN, Ewald PaiNN, Equiformer V1, and Equiformer V3, and to the EDM and JODO generators.
\item \textbf{Better homochirality and geometric validity.} Against a control that adds the same number of edges, LHF improves both the homochiral fraction and geometric validity for every backbone. For EGNN, the homochiral fraction rises from 45.63\% to 85.20\% and validity from 11.99\% to 70.27\%. Equiformer V3 is already reflection-sensitive, yet LHF still raises its homochiral fraction from 78.37\% to 85.42\% and its validity from 48.29\% to 90.65\%. These gains therefore go beyond handedness alone.
\item \textbf{Learning a non-racemic enantiomeric ratio with reflection-equivariant backbones.} Conditioning on a fixed right-handed frame removes reflection symmetry while keeping equivariance under joint proper rotations of atoms and frame. Under the assumptions of Section~\ref{sec:method}, sampling with the identity frame recovers the data distribution of every rotation-invariant observable. On Chignolin, the four reflection-equivariant baselines produce nearly racemic mixtures. With LHF, all five backbones give L fractions between 67.3\% and 70.6\% among homochiral samples, against a target of 70\%.
\end{itemize}

\section{Related Work}
\label{sec:related-work}

\paragraph{Equivariant networks and generators.} Equivariant molecular generation became standard with EDM~\citep{edm}, which diffuses coordinates with an $E(3)$-equivariant EGNN denoiser. Later generators kept this design while modeling latent spaces~\citep{xu2023geoldm}, molecular graphs and coordinates jointly~\citep{vignac2023midi,huang2023learningjoint2d}, or Boltzmann distributions of peptides~\citep{klein2023efm,klein2024tbg}. These generators build on a longer line of architectures that enforce exact equivariance. Tensor Field Networks~\citep{tfn} and Equiformer~\citep{equiformer} use spherical harmonics and tensor products. PaiNN~\citep{painn} propagates scalar and vector features. EGNN~\citep{egnn} updates coordinates using only scalar messages and relative displacements. The expressive power of these architectures has also been studied. \citet{villar2021scalars} show that $O(d)$-equivariant functions can be expressed through invariant scalars, \citet{dym2021universality} prove that Tensor Field Networks are universal, and \citet{joshi2023expressive} show that invariant layers, unlike equivariant ones, fail to distinguish certain geometric graphs. Beyond expressivity, sparse message passing can create communication bottlenecks by compressing distant information into finite-width features~\citep{oversquashing}. Virtual nodes connected to all atoms offer a cheap remedy~\citep{gilmer2017mpnn}. FastEGNN~\citep{fastegnn} learns a small ordered set of $E(3)$-equivariant virtual nodes, regularized by a distribution-matching loss, and Ewald message passing~\citep{ewald} adds long-range Fourier interactions. All of these approaches build symmetry into the architecture itself.

\paragraph{Canonicalization.} Canonicalization takes the opposite route and removes the symmetry from the input instead. It maps each input to a standard orientation, so that a non-equivariant network can process it. The simplest canonicalizers use principal axes, as in PCA-based frame averaging~\citep{frameaveraging,duval2023faenet}, or least-squares alignment to a reference structure~\citep{kabsch1976}. Learned canonicalizers predict the orientation with a small equivariant network~\citep{kaba2211,mondal2023adaptation}, often by orthonormalizing two predicted vectors and completing the frame with a cross product~\citep{winter2202,zhou2019rotation}. In molecular generation, canonicalization has recently matched or improved on equivariant models. \citet{sareen2025canonicalization} learn the canonicalizer jointly with a non-equivariant network and report better sample quality and faster inference in preliminary experiments. RADM~\citep{ding2025radm} reaches quality comparable to equivariant diffusion through learned rotational alignment, and canonical diffusion~\citep{zhou2026canonicalization} outperforms equivariant baselines at similar or lower cost. The weakness lies in the canonicalizer itself. PCA frames have sign ambiguities and become unstable near repeated eigenvalues, and \citet{dym2024frames} prove that continuous canonicalization of point clouds under rotations is impossible on the full domain. Every canonicalizer must therefore jump somewhere, and a non-equivariant network that receives canonicalized coordinates sees each jump as a rotation of its entire input. These generators, together with the invariant variant of \citet{guo2025frames}, follow the same recipe: canonicalize the data, then learn with a non-equivariant network. The other variants of \citet{guo2025frames} recompute frames from noisy states at every step, and \citet{xu2026quotientspacediffusionmodels} diffuse directly on the quotient space.

\paragraph{Augmentation, symmetrization, and symmetry breaking.} Beyond building symmetry into the architecture or removing it from the input, other methods handle symmetry through data augmentation, averaging, or deliberate symmetry breaking. Some models drop equivariance and learn symmetry from random rotations, including AlphaFold~3~\citep{alphafold3} and ADiT~\citep{joshi2025adit}. MCF~\citep{wang2024mcf} also omits rotational equivariance. Orbit Diffusion~\citep{orbitdiffusion} reduces the gradient variance of such training. Symmetrization methods recover exact equivariance by averaging over frames~\citep{frameaveraging,lin2024mfa}, sampling group elements from a learned distribution~\citep{kim2023lps}, or symmetrizing diffusion transitions~\citep{symdiff}. SymPE~\citep{lawrence2025sympe} instead breaks symmetry by feeding an equivariant network a positional encoding drawn through randomized canonicalization. Symmetry breaking is also the central issue for chirality, where the symmetry in question is reflection rather than rotation.

\paragraph{Chirality-aware generation.} The methods above concern proper rotations, but chiral molecules also require a decision about reflections. With reflection-invariant priors and conditioning, an $O(3)$-equivariant generative process assigns equal probabilities to mirror-related events~\citep{fmg}. Boltzmann generators for peptides therefore mirror or discard samples of the wrong handedness after generation~\citep{klein2023efm,klein2024tbg}, which fixes one target handedness but cannot learn a population ratio. Other models build handedness into each layer through local cross-product frames~\citep{clofnet}, chirality-aware messages~\citep{gcdm}, or reflection-sensitive coordinate updates~\citep{diffsbdd}. Protein models use residue frames defined by backbone atoms~\citep{jumper2021alphafold,yim2023framediff}. FMG~\citep{fmg}, the closest work in goal, learns skewed enantiomer populations with field representations and reference rotations instead of a graph denoiser. Torsional Diffusion~\citep{torsionaldiffusion} keeps a specified chirality fixed, and ChIRo~\citep{adams2022chiro} and ChiENN~\citep{gainski2023chienn} learn chirality-sensitive representations for property prediction.

\paragraph{Positioning LHF.} LHF draws on each of these lines of work. It keeps an equivariant backbone, learns a frame as canonicalization methods do, attaches that frame through auxiliary nodes in the spirit of virtual nodes, and uses its handedness to break reflection symmetry. In this sense, LHF combines canonicalization with an equivariant network instead of replacing that network. LHF and canonicalize-then-non-equivariant methods target the same canonical denoiser but represent it with different function classes; see Section~\ref{sec:discussion} for more discussion.

\section{Preliminaries}
\subsection{Diffusion generative model}
Let \(X_0\sim p_{\mathrm{data}}\) be a data sample and \(Z\sim\mathcal N(0,I)\) independent Gaussian noise. We define
\[
X_t=\alpha_tX_0+\sigma_tZ,\qquad t\in[0,1],
\]
where \(\alpha_t\) and \(\sigma_t\) are prescribed differentiable schedules, with \((\alpha_0,\sigma_0)=(1,0)\) and terminal coefficients chosen so that \(p_1\), the distribution of \(X_1\), is Gaussian or approximately Gaussian. We write \(p_t\) for the marginal distribution of \(X_t\).

Common diffusion and flow-matching objectives on these paths take the form
\begin{equation}
\mathcal L(\theta)
=
\mathbb E_{t,X_0,Z}
\left[
w(t)\left\|
f_\theta(X_t,t)-T_t(X_0,Z)
\right\|^2
\right],
\label{eq:diffusionloss}
\end{equation}
where \(w(t)>0\), and the target \(T_t\) is computed from the data–noise pair. Training is therefore ordinary supervised regression: the input is the noisy state and the time, and the label is computed from the clean sample and the noise that produced it. For example, noise prediction uses \(T_t=Z\), while flow matching\revise{~\citep{lipman2023flow,albergo2023interpolants}} uses
\(
T_t=\dot\alpha_tX_0+\dot\sigma_tZ.
\)

These choices of target are interchangeable. Consider any target \(T_t=a_tX_0+b_tZ\) with \(a_t\sigma_t\neq b_t\alpha_t\), which includes noise, clean-sample, and velocity prediction. Given \(X_t=x\), the identity \(Z=(X_t-\alpha_tX_0)/\sigma_t\) makes the prediction an affine function of a clean-sample estimate \(\hat x_0\), and the regression error becomes
\[
T_t-f_\theta=\Bigl(a_t-\frac{b_t\alpha_t}{\sigma_t}\Bigr)\bigl(X_0-\hat x_0\bigr),\qquad \sigma_t>0.
\]
Every such objective therefore learns the same conditional expectation \(\mathbb E[X_0\mid X_t]\), and changing the target only rescales the weighting \(w(t)\). The schedule \((\alpha_t,\sigma_t)\) plays a similar role: the continuous-time variational bound is invariant to the schedule except at its endpoints~\citep{kingma2021vdm}, and the common diffusion objectives are weighted integrals of ELBOs over noise levels that differ only in their weighting~\citep{kingma2023understanding}. Different targets therefore share the same population optimum, and different schedules mainly change how training error is weighted across noise levels.

Generation reverses the noising path. Sampling starts from $X_1\sim p_1$ and integrates a reverse-time SDE or the probability-flow ODE from $t=1$ to $t=0$, or applies a discretized ancestral sampler. Each step depends on the data only through the learned prediction, since $\mathbb E[X_0\mid X_t]$ determines the score $\nabla\log p_t(X_t)=(\alpha_t\,\mathbb E[X_0\mid X_t]-X_t)/\sigma_t^2$. The sampler is therefore a fixed map from the network output to the next state, and any target in \eqref{eq:diffusionloss} can drive any of these samplers.

LHF leaves this regression problem unchanged. It adds a frame computed from the clean sample to the network input and keeps the backbone's own target, schedule, and weighting (Section~\ref{sec:method}). Because these choices are interchangeable, the construction applies to any objective of the form \eqref{eq:diffusionloss}, and at generation it changes only the network input, not the sampler (Section~\ref{sec:generation}). The appendices list the objective used in each experiment.

\subsection{Symmetry and equivariance}
\label{sec:equivariance}
A group $G$ acts on a vector space $V$ through a representation $\rho_V:G\to GL(V)$, a homomorphism satisfying $\rho_V(gh)=\rho_V(g)\rho_V(h)$. A map $f:V\to W$ is \emph{equivariant} if
\[
f\bigl(\rho_V(g)x\bigr)=\rho_W(g)f(x)\qquad\text{for all }g\in G,\ x\in V,
\]
and \emph{invariant} when $\rho_W$ is the trivial representation. A distribution on $V$ is invariant if $\rho_V(g)X\overset{d}{=}X$ for every $g\in G$.

For molecules, the relevant groups are permutations of atoms, translations, the orthogonal group $O(3)=\{Q\in\mathbb R^{3\times3}:Q^\top Q=I\}$, and its subgroup of proper rotations $SO(3)=\{Q\in O(3):\det Q=1\}$. Every element of $O(3)$ is a proper rotation, possibly composed with the inversion $-I$, so $O(3)\cong SO(3)\times\{\pm I\}$. A molecular conformation is represented by $X\in\mathbb{R}^{N\times 3}$, whose rows contain the coordinates of $N$ atoms. We remove translations by centering the physical coordinates, so that $\mathbf{1}^{\top}X=0$. Orthogonal transformations act on the right, $X\mapsto XQ$ with $Q\in O(3)$, so each row carries the vector representation. Permutations act by $X\mapsto PX$, and scalar atom attributes $a$ carry the trivial representation of $O(3)$.

Every finite-dimensional representation of $SO(3)$ decomposes into irreducible representations of degree $\ell\in\{0,1,2,\ldots\}$ and dimension $2\ell+1$, given by Wigner $D$-matrices. Degree $0$ corresponds to scalars and degree $1$ to vectors. Each irreducible representation of $O(3)$ additionally carries a parity $p\in\{\pm1\}$, the sign it acquires under the inversion $-I$. Displacement vectors have odd parity ($\ell=1$, $p=-1$). The cross product of two vectors is a pseudovector ($\ell=1$, $p=+1$), and the triple product $\det[u,v,w]$ is a pseudoscalar ($\ell=0$, $p=-1$). Pseudoscalars are invariant under proper rotations but change sign under reflections, so they encode handedness; the signed chiral volume in Eq.~\eqref{eq:lhf-chig-volume} is an example. Equivariant networks build their features from these representations: EGNN uses scalars and relative displacements~\citep{egnn}, PaiNN uses scalar and vector features~\citep{painn}, and Tensor Field Networks and Equiformer combine higher-degree features through tensor products~\citep{tfn,equiformer}. A network whose layers respect parity is $O(3)$-equivariant; one that respects only proper rotations is $SO(3)$-equivariant. Symmetry passes from the denoiser to the generated distribution. If the prior is $G$-invariant and every reverse step is $G$-equivariant, then the distribution of generated samples is $G$-invariant~\citep{edm}. The molecular distributions we model, $p_{\mathrm{data}}(X\mid a)$, are invariant under atom permutations and proper rotations but need not be invariant under reflections.

\section{Learned Handed Frames}
\label{sec:method}
Learned handed frames condition an equivariant backbone on a learned right-handed orthonormal frame $F\in SO(3)$, supplied through three ordered auxiliary nodes. During training, an encoder extracts the frame from the clean conformation. During generation, every denoiser call receives the identity frame, held fixed across the reverse trajectory.

\subsection{Learning a right-handed frame}

Let $X\in\mathbb{R}^{N\times 3}$ denote centered atom coordinates and $a\in\mathbb{R}^{N\times p}$ denote scalar atom attributes. A lightweight $O(3)$-equivariant encoder $g_\phi$ produces two vectors:
\[
(y_1,y_2)=g_\phi(X,a),
\qquad y_1,y_2\in\mathbb{R}^{3}.
\]
The encoder is invariant to simultaneous permutations of atom coordinates and attributes, and equivariant under orthogonal transformations.

We construct a right-handed orthonormal frame by applying Gram--Schmidt orthogonalization and completing the basis with a cross product:
\[
\begin{aligned}
z_1 &= \frac{y_1}{\|y_1\|},
&
u_2 &= y_2-(y_2\cdot z_1)z_1,\\
z_2 &= \frac{u_2}{\|u_2\|},
&
z_3 &= z_1\times z_2.
\end{aligned}
\]
Writing the basis vectors as rows gives
\[
F_\phi(X,a)
=
\begin{bmatrix}
z_1^\top\\
z_2^\top\\
z_3^\top
\end{bmatrix}
\in SO(3).
\]
For every proper rotation $R\in SO(3)$, the frame satisfies
\[
F_\phi(XR,a)=F_\phi(X,a)R.
\]
Under an improper orthogonal transformation $Q\in O(3)$ with $\det(Q)=-1$, the cross product changes the sign of the third axis:
\[
F_\phi(XQ,a)
=
\operatorname{diag}(1,1,-1)\,F_\phi(X,a)Q.
\]
The frame is $SO(3)$-equivariant under the action on its rows. Cross-product completion is used in prior local-frame networks~\citep{clofnet} and learned pose representations~\citep{winter2202,zhou2019rotation}. The encoder receives scalar atom attributes and coordinates, with no atom-index embeddings or explicit chirality labels. The construction requires $y_1\neq 0$ and $u_2\neq 0$; Appendix~\ref{app:lhf-degeneracy} specifies its domain and numerical handling.

\subsection{Frame-Conditioned Training}
\label{sec:fc-training}

\paragraph{Backbone augmentation.} Let $f_\theta(X,a,t)$ denote a rotation-equivariant denoising backbone with an $N\times3$ vector output. The construction applies to both $O(3)$- and $SO(3)$-equivariant backbones. Diffusion time $t$ can enter through scalar node features.

Given an ordered frame $F\in SO(3)$, we introduce three auxiliary nodes whose coordinates are the rows of $\rho F$, where $\rho>0$ is a fixed frame scale. The augmented coordinates and scalar features are
\[
\begin{aligned}
\widehat X&=
\begin{bmatrix}
X\\
\rho F
\end{bmatrix}
\in\mathbb{R}^{(N+3)\times 3},\\
\widehat a&=
\begin{bmatrix}
a & \mathbf{0}_{N\times 3} & \mathbf{1}_{N\times 1}\\
\mathbf{0}_{3\times p} & I_3 & \mathbf{0}_{3\times 1}
\end{bmatrix}
\in\mathbb{R}^{(N+3)\times(p+4)}.
\end{aligned}
\]
The four additional channels distinguish physical atoms from the three ordered frame axes. Physical atoms receive the label $(0,0,0,1)$, while frame nodes receive $(1,0,0,0)$, $(0,1,0,0)$, and $(0,0,1,0)$, respectively. The original atom-attribute channels are set to zero for frame nodes.

We retain the backbone\textquotesingle s atom--atom edge rule, add bidirectional edges between every atom and each frame node, and connect each pair of distinct frame nodes in both directions. The augmentation adds three nodes and $6N+6$ directed edges. The input embedding accommodates the four role channels. Frame positions specify the conditioning input to each denoiser call and are held fixed across diffusion steps. Hidden features and any internal coordinate updates follow the backbone integration.

We define the frame-conditioned network as
\[
f_\theta^{\mathrm{fc}}(X,F,a,t)
=
\Pi_{\mathrm c}P_{\mathrm{atom}}\,
\widetilde f_\theta(\widehat X,\widehat a,t)
\in\mathbb{R}^{N\times 3},
\]
Here $\widetilde f_\theta$ is the augmented backbone and $P_{\mathrm{atom}}$ selects the physical-atom vector outputs. The projection $\Pi_{\mathrm c}V=V-\mathbf 1(\mathbf 1^\top V)/N$ centers the physical-coordinate predictions. Graph connectivity is suppressed in the notation. Appendix~\ref{app:frame-encoder} describes the encoder. 

\paragraph{Training objective.} Consider the forward noising process
\[
X_t=\alpha_tX_0+\sigma_t Z,
\qquad t\in[0,1],
\]
where $X_0$ is a clean conformation and $Z\sim\mathcal N_{\mathrm c}(0,I)$ is a standard Gaussian on the centered coordinate subspace
\[
\mathcal X_{\mathrm c}
=
\{X\in\mathbb R^{N\times 3}:\mathbf 1^\top X=0\}.
\]
Let $T_t(X_0,Z)$ denote the regression target of the base diffusion objective in \eqref{eq:diffusionloss}, and let $w(t)$ be its loss weighting. We retain this target and weighting, but condition the network on the frame extracted from $X_0$:
\begin{equation}
\label{eq:fcloss}
\begin{aligned}
&\mathcal L_{\mathrm{FC}}(\theta,\phi)\\
&= \mathbb E_{(X_0,a),t,Z}\Bigl[w(t)\bigl\|
f_\theta^{\mathrm{fc}}\bigl(X_t,F_\phi(X_0,a),a,t\bigr){}-T_t(X_0,Z)\bigr\|_F^2
\Bigr].
\end{aligned}
\end{equation}
Here $\|\cdot\|_F$ denotes the Frobenius norm. The encoder receives the clean conformation $X_0$, whereas the denoising backbone receives the noisy conformation $X_t$, the frame, atom attributes, and diffusion time. We optimize $\theta$ and $\phi$ jointly by differentiating through the frame.

\subsection{Generation without the Encoder}
\label{sec:generation}

Generation uses only the trained frame-conditioned denoiser. We fix the frame to the identity, draw $X_1\sim\mathcal N_{\mathrm c}(0,I)$, and run the base reverse-time sampler with $f_\theta^{\mathrm{fc}}(X_t,I_3,a,t)$ in place of the unconditioned prediction. The frame nodes stay at the rows of $\rho I_3$ throughout and are not part of the generated molecule. The encoder is never evaluated, so sampling costs only three extra nodes and $6N+6$ edges over the base model. The following result shows that fixing the frame does not bias the generated molecules.

\begin{theorem}[Identity-frame sampling, informal]
\label{thm:sampling-correctness}
Fix the atom attributes $a$. Assume that the data are invariant under proper rotations, $X_0R\overset{d}{=}X_0$ for every $R\in SO(3)$; that the frame $F_0=F_\phi(X_0,a)$ is well defined almost surely and rotation equivariant, $F_\phi(X_0R,a)=F_0R$; and that the terminal state is the centered Gaussian used for initialization and is independent of $F_0$. If the sampler follows the exact frame-conditioned reverse process, then an identity-frame sample $X^{(I)}$ satisfies
\[
X^{(I)}R\overset{d}{=}X_0
\]
for an independent rotation $R$ drawn from the Haar measure on $SO(3)$, the uniform distribution over proper rotations~\citep{mezzadri2007random}. In particular, $X^{(I)}$ reproduces the data distribution of every rotation-invariant observable.
\end{theorem}

\begin{proof}[Proof sketch]
Because training conditions on $F_0$ (Section~\ref{sec:fc-training}), the exact sampler with a fixed frame $F$ draws from $p(X_0\mid F_0=F,a)$; the frame-independent Gaussian start serves every $F$. Two facts relate these conditionals. First, encoder equivariance and data invariance give $F_0R\overset{d}{=}F_0$, so $F_0$ is Haar distributed. Second, rotating a sample by $S\in SO(3)$ maps the event $\{F_0=I_3\}$ to $\{F_0=S\}$ and preserves the data law, so $(X_0\mid F_0=S)\overset{d}{=}(X_0\mid F_0=I_3)\,S$. Averaging over the Haar-distributed frame gives $X_0\overset{d}{=}X^{(I)}R$. Appendix~\ref{app:symmetry-guarantees} gives the formal proof.
\end{proof}

\paragraph{Canonical-coordinate interpretation.} Without a frame input, canonicalizing the input of an equivariant network has no effect, since $f_\theta(XF^\top,a,t)F=f_\theta(X,a,t)$ for every $F\in SO(3)$. With the frame input, joint equivariance gives
\[
f_\theta^{\mathrm{fc}}(X,F,a,t)F^\top
=f_\theta^{\mathrm{fc}}(XF^\top,I_3,a,t).
\]
Identity-frame sampling therefore generates directly in the learned canonical pose, and LHF can be read as learned canonicalization in which the frame enters through auxiliary nodes (Section~\ref{sec:discussion}).

\section{Experiments}
\label{sec:experiments}

We evaluate LHF on homochirality, enantiomeric ratio, and molecular-generation quality. On Chignolin, we assess recovery of the prescribed 70:30 enantiomeric ratio. On QM9 and GEOM-Drugs, we assess chemical and geometric generation quality.

\subsection{Chignolin}
\label{sec:chignolin-experiment}

We model CLN025, a ten-residue Chignolin variant (YYDPETGTWY; 93 heavy atoms), using $106\,\mu\mathrm{s}$ of molecular dynamics (MD) data at $340\,\mathrm{K}$. The original MD snapshots are the natural L-peptide, so all nine $\alpha$-carbon stereocenters have the L configuration. We reflect 30\% of the snapshots across a fixed coordinate plane. Reflection inverts every stereocenter and yields conformations of the D-enantiomer, giving a 70:30 enantiomeric ratio of L to D.

A generated conformation is homochiral if all nine non-glycine residues have the L configuration or all have the D configuration. The homochiral fraction is the fraction of generated conformations satisfying this criterion. Conformations with mixed configurations are heterochiral diastereomers. Among homochiral conformations, we report the L/D percentages, which estimate the enantiomeric ratio, with a target of 70/30. Geometric validity tests bond lengths, angles, steric clashes and more. Appendix~\ref{app:lhf-chignolin-evaluations} gives the thresholds and definitions.

We evaluate LHF with five backbones: EGNN \citep{edm}, PaiNN \citep{painn}, Ewald PaiNN \citep{ewald}, Equiformer V1 \citep{equiformer}, and Equiformer V3 \citep{liao2026equiformerv3scalingefficientexpressive}. Within each backbone, we compare the baseline and LHF variants using matched optimization and diffusion hyperparameters. Architectural settings and modifications are documented in Appendix~\ref{app:hyperparams-chignolin}. For the Base + edges control, we add 282 missing atom--atom pairs in both directions, matching LHF\textquotesingle s 564 additional directed edges. EGNN selects pairs in increasing chemical shortest-path distance. Radius-based backbones select the closest absent pairs using the current noisy coordinates. 

LHF improves the homochiral fraction and geometric validity over both controls for every backbone (Table~\ref{tab:chignolin_lhf}). Relative to Base + edges, the EGNN homochiral fraction rises from 45.63\% to 85.20\% and geometric validity from 11.99\% to 70.27\%. For PaiNN, the corresponding increases are 85.28\% to 89.63\% and 87.56\% to 93.45\%. These comparisons establish the benefit of full LHF frame conditioning at a matched added edge count. Among homochiral samples, the L fraction ranges from 67.3\% to 70.6\% across the five LHF models, close to the target of 70\%. The reflection-equivariant baselines produce approximately racemic mixtures. For Equiformer V3, the L fraction is 64.5\% with Base, 67.1\% with Base + edges, and 69.9\% with LHF.

Ewald PaiNN provides a baseline with explicit long-range Fourier-space interactions~\citep{ewald}. LHF raises its homochiral fraction from 85.75\% to 89.40\% and geometric validity from 88.13\% to 93.26\% relative to Base + edges. LHF also improves Equiformer V3, which already allows reflection-sensitive predictions: its homochiral fraction increases from 78.37\% to 85.42\% and geometric validity from 48.29\% to 90.65\%. LHF therefore benefits both reflection-equivariant and proper-rotation-equivariant backbones.

\begin{table}[tbp]
\centering
\caption{Chignolin results on 10,000 generated samples per run. Base uses the original physical graph. Base + edges adds 564 directed physical edges to match the LHF auxiliary edge budget. Homo.\ denotes the homochiral fraction (all nine stereocenters L or all D), and Valid denotes geometric validity. L/D gives the percentages
of homochiral samples that are all L and all D, respectively (target 70/30). Base uses the backbone's original graph.
Base + edges adds 564 (6N + 6) directed atom--atom edges to match the number
of edges added by LHF.}
\label{tab:chignolin_lhf}
\small
\setlength{\tabcolsep}{3pt}
\begin{adjustbox}{max width=\columnwidth}
\begin{tabular}{@{}llrrr@{}}
\toprule
Model & Method & Homo.\ (\%) & Valid (\%) & L/D (\%) \\
\midrule
EGNN & Base & 3.39 & 0.00 & 47.2/52.8 \\
     & Base + edges & 45.63 & 11.99 & 49.8/50.2 \\
     & LHF & \textbf{85.20} & \textbf{70.27}
           & \textbf{67.3/32.7} \\
\midrule
PaiNN & Base & 84.14 & 79.81 & 49.0/51.0 \\
      & Base + edges & 85.28 & 87.56 & 49.2/50.8 \\
      & LHF & \textbf{89.63} & \textbf{93.45}
            & \textbf{69.3/30.7} \\
\midrule
Ewald PaiNN & Base & 84.41 & 81.68 & 49.0/51.0 \\
            & Base + edges & 85.75 & 88.13 & 49.0/51.0 \\
            & LHF & \textbf{89.40} & \textbf{93.26}
                  & \textbf{69.3/30.7} \\
\midrule
Equiformer V1 & Base & 60.88 & 9.25 & 49.2/50.8 \\
              & Base + edges & 76.62 & 46.16 & 49.4/50.6 \\
              & LHF & \textbf{79.48} & \textbf{89.07}
                    & \textbf{70.6/29.4} \\
\midrule
Equiformer V3 & Base & 61.26 & 9.25 & 64.5/35.5 \\
              & Base + edges & 78.37 & 48.29 & 67.1/32.9 \\
              & LHF & \textbf{85.42} & \textbf{90.65}
                    & \textbf{69.9/30.1} \\
\bottomrule
\end{tabular}
\end{adjustbox}
\end{table}

\subsection{Molecular generation}
\label{sec:molecular-generation}

We further evaluate LHF on QM9 and GEOM-Drugs. We evaluate chemical and geometric quality under each baseline\textquotesingle s evaluator. Atom stability, molecule stability, and chemical validity are reported for all models. For models that explicitly generate bonds, we also report valid-and-connected (V\&C) and valid-and-unique (V\&U) fractions.

For JODO, we evaluate generated bond graphs and graphs inferred from coordinates; for EDM, we evaluate coordinate-inferred graphs. Geometry scores compare generated and reference bond-length, bond-angle, and dihedral distributions using the averaged squared maximum mean discrepancy (reported as MMD). Lower scores indicate closer agreement under the specified graph construction and kernel. Appendix~\ref{app:lhf-molecular-evaluations} gives the estimator and its treatment of missing geometry types.

We integrate LHF into EDM \citep{edm}, which uses an EGNN denoiser, and JODO \citep{huang2023learningjoint2d}, which jointly models molecular graphs and three-dimensional structures. We retain the published backbone hyperparameters and report the evaluation checkpoints in Tables~\ref{tab:lhf-qm9} and~\ref{tab:lhf-drugs}.

On QM9, LHF-EDM has 82.27\% molecule stability and lower values for all three geometry MMDs than the published EDM reference (81.7\% molecule stability); atom stability is 98.47\% versus 98.6\%. LHF-JODO has 99.23\% molecule stability on generated graphs versus the published 98.8\%, with higher V\&C and V\&U. Its dihedral MMD is $2.55\times10^{-4}$ versus $6.29\times10^{-4}$; bond and angle MMDs are higher. The published-reference comparisons use the training budgets and evaluation settings identified in Table~\ref{tab:lhf-qm9}.

On GEOM-Drugs, LHF-JODO improves all reported graph metrics relative to our reproduced JODO baseline. Validity increases from 88.60\% to 91.15\% on generated graphs and from 3.87\% to 10.68\% on coordinate-inferred graphs. The coordinate-inferred evaluation tests the chemical graph reconstructed from generated geometry. Bond-length and bond-angle MMDs decrease, while dihedral MMD rises from $4.68\times10^{-4}$ to $8.24\times10^{-4}$. LHF-EDM has lower values for all three MMDs than the published EDM reference.

\begin{table}[tbp]
\centering
\caption{\textbf{LHF with EDM and JODO on QM9.}
LHF results use archived MLP encoders and 10,000 samples per model.
The EMA checkpoints are epoch 1,240 for LHF-EDM and epoch 400 for
LHF-JODO. Atom and Mol. denote atom and molecule stability.
V\&C and V\&U denote valid-and-connected and valid-and-unique
molecules. Graph metrics are percentages. Geometry MMD is
dimensionless and uses coordinate-inferred bonds for LHF-EDM and
generated bonds for LHF-JODO. Pub. entries are published baselines
\citep{huang2023learningjoint2d}. A dash denotes an unavailable metric.
Bold marks the best reported value in each column within each model group.}
\label{tab:lhf-qm9}
\small
\setlength{\tabcolsep}{3pt}
\renewcommand{\arraystretch}{1.05}
\begin{tabular*}{\textwidth}{@{\extracolsep{\fill}}lrrrrr@{}}
\toprule
\multicolumn{6}{@{}l}{\textit{(a) Generated bond graphs}} \\
Model & Atom $\uparrow$ & Mol. $\uparrow$ & Validity $\uparrow$
      & V\&C $\uparrow$ & V\&U $\uparrow$ \\
\midrule
JODO (pub.) & 99.9 & 98.8 & --- & 99.0 & 96.0 \\
LHF-JODO    & \textbf{99.93} & \textbf{99.23} & \textbf{99.36}
            & \textbf{99.34} & \textbf{96.40} \\
\bottomrule
\end{tabular*}
\par\smallskip
\begin{tabular*}{\textwidth}{@{\extracolsep{\fill}}lrrrrrr@{}}
\toprule
\multicolumn{7}{@{}l}{\textit{(b) Coordinate-inferred graphs and geometry distributions}} \\
& \multicolumn{3}{c}{Coordinate-inferred graphs (\%)}
& \multicolumn{3}{c}{Geometry MMD} \\
\cmidrule(lr){2-4}\cmidrule(l){5-7}
Model & Atom $\uparrow$ & Mol. $\uparrow$ & Validity $\uparrow$
      & Bond $\downarrow$ & Angle $\downarrow$ & Dihedral $\downarrow$ \\
\midrule
EDM (pub.) & \textbf{98.6} & 81.7 & ---
           & 0.1303 & 0.0182 & $6.64\!\times\!10^{-4}$ \\
LHF-EDM    & 98.47 & \textbf{82.27} & \textbf{92.20}
           & \textbf{0.1106} & \textbf{0.0140} & {\boldmath$3.90\!\times\!10^{-4}$} \\
\midrule
JODO (pub.) & 99.2 & 93.4 & ---
            & \textbf{0.1475} & \textbf{0.0121} & $6.29\!\times\!10^{-4}$ \\
LHF-JODO    & \textbf{99.51} & \textbf{94.53} & \textbf{97.52}
            & 0.1538 & 0.0127 & {\boldmath$2.55\!\times\!10^{-4}$} \\
\bottomrule
\end{tabular*}
\end{table}

\begin{table}[tbp]
\centering
\caption{\textbf{LHF with EDM and JODO on GEOM-Drugs.}
LHF-JODO uses the epoch-75 EMA checkpoint and LHF-EDM uses the
epoch-15 EMA checkpoint, each with 10,000 unfiltered samples.
LHF-JODO is evaluated with the archived original JODO evaluator.
Pub. entries are published baselines \citep{huang2023learningjoint2d}.
Atom and Mol. denote atom and molecule stability. V\&C and V\&U denote
valid-and-connected and valid-and-unique molecules. Graph metrics are
percentages. MMD is dimensionless. Bold marks the best reported value
in each column within each model group.}
\label{tab:lhf-drugs}
\small
\setlength{\tabcolsep}{3pt}
\renewcommand{\arraystretch}{1.05}
\begin{tabular*}{\textwidth}{@{\extracolsep{\fill}}lrrrrr@{}}
\toprule
\multicolumn{6}{@{}l}{\textit{(a) Generated bond graphs}} \\
Model & Atom $\uparrow$ & Mol. $\uparrow$ & Validity $\uparrow$
      & V\&C $\uparrow$ & V\&U $\uparrow$ \\
\midrule
JODO (pub.)    & \textbf{100.0} & \textbf{98.1} & ---
               & \textbf{87.4} & 90.5 \\
JODO (reprod.) & 99.94 & 97.38 & 88.60 & 84.39 & 88.60 \\
LHF-JODO       & 99.95 & 97.75 & \textbf{91.15}
               & 86.40 & \textbf{91.14} \\
\bottomrule
\end{tabular*}
\par\smallskip
\begin{tabular*}{\textwidth}{@{\extracolsep{\fill}}lrrrrrr@{}}
\toprule
\multicolumn{7}{@{}l}{\textit{(b) Coordinate-inferred graphs and geometry distributions}} \\
& \multicolumn{3}{c}{Coordinate-inferred graphs (\%)}
& \multicolumn{3}{c}{Geometry MMD} \\
\cmidrule(lr){2-4}\cmidrule(l){5-7}
Model & Atom $\uparrow$ & Mol. $\uparrow$ & Validity $\uparrow$
      & Bond $\downarrow$ & Angle $\downarrow$ & Dihedral $\downarrow$ \\
\midrule
EDM (pub.) & 83.1 & 0.2 & --- & 0.4286 & 0.4959 & 0.0146 \\
LHF-EDM    & \textbf{84.03} & \textbf{0.4} & ---
           & \textbf{0.4215} & \textbf{0.4398} & \textbf{0.0138} \\
\midrule
JODO (pub.)    & 84.5 & 1.0 & ---
               & 0.0849 & \textbf{0.0115} & $6.68\!\times\!10^{-4}$ \\
JODO (reprod.) & 82.75 & 0.46 & 3.87
               & 0.0695 & 0.0202 & {\boldmath$4.68\!\times\!10^{-4}$} \\
LHF-JODO       & \textbf{85.30} & \textbf{1.77} & \textbf{10.68}
               & \textbf{0.0610} & 0.0192 & $8.24\!\times\!10^{-4}$ \\
\bottomrule
\end{tabular*}
\end{table}

\FloatBarrier
\section{Discussion}
\label{sec:discussion}

\paragraph{LHF versus canonicalize-then-non-equivariant models.} Section~\ref{sec:related-work} positions LHF as canonicalization combined with an equivariant network. Here we compare it with canonicalization methods that pass canonicalized coordinates to a non-equivariant network~\citep{sareen2025canonicalization,ding2025radm,zhou2026canonicalization}. Feeding canonicalized coordinates to an equivariant network alone would change nothing. The network must also see the frame, and LHF provides it as three auxiliary nodes rather than as a change of coordinates. The backbone stays equivariant under joint rotations of atoms and frame, and Section~\ref{sec:method} shows that this still admits a canonical-coordinate interpretation. LHF and canonicalize-then-non-equivariant methods therefore target the same canonical denoiser, and handedness alone does not separate them, since a non-equivariant network is already reflection-sensitive. They differ in the function class used to represent that denoiser, which gives LHF two structural properties.

First, the backbone processes relative geometry, such as bond lengths, angles, and local packing, with its built-in equivariant operations, and orientation enters only through atom--frame messages. Global canonicalization fixes a single orientation per molecule, but a flexible molecule still presents its bonds and side chains in many orientations within that frame. LHF handles these local orientations exactly, whereas a non-equivariant network must learn them from data.

Second, the LHF function class contains the plain equivariant backbone, which is recovered when the network ignores the frame nodes. Where the learned frame is ambiguous, for example near the discontinuities that every canonicalizer must have~\citep{dym2024frames}, LHF can fall back on equivariant predictions. A non-equivariant network has no such fallback. In the limit of an uninformative frame, LHF reduces to its equivariant backbone, while a canonicalize-then-non-equivariant model reduces to training with rotation augmentation. LHF also reuses an existing equivariant architecture, together with its edge rule and diffusion target, so it applies to established backbones without redesigning them.

\paragraph{Limitations.} The identity-frame guarantee assumes nondegenerate equivariant frames, independence at terminal noise, and an exact conditional reverse process. Finite noise schedules introduce terminal-distribution mismatch, while learned reverse dynamics introduce sampling approximation. The formal guarantee concerns coordinate generation conditional on fixed atom attributes. Chignolin evaluates a constructed non-racemic mixture of one peptide; its enantiomeric-ratio estimates condition on homochirality. The current comparisons establish the effect of LHF as a whole. Isolating frame learning, chirality information, and information exchange requires additional ablations, and comparisons with published molecular-generation results require matched training budgets and evaluators.

\section{Conclusion}
\label{sec:conclusion}
Learned handed frames supply a learned right-handed orthonormal frame to an equivariant backbone through three ordered auxiliary nodes. The encoder learns from clean conformations under the base diffusion objective, and generation uses the identity frame without evaluating the encoder. Across five Chignolin backbones, LHF improves homochirality and geometric validity over controls with the same added edge count. The L fraction among homochiral samples ranges from 67.3\% to 70.6\% for a 70\% target. Gains on the reflection-sensitive Equiformer V3 indicate that frame conditioning helps beyond enabling non-racemic mixtures. Experiments with EDM and JODO extend the approach to joint molecular graph and coordinate generation.

\clearpage
\bibliographystyle{plainnat}
\bibliography{references}

\clearpage

\appendix

\section{Symmetry Guarantees}
\label{app:symmetry-guarantees}

Recall that all conformations are centered and all Gaussian coordinate distributions are supported on the centered coordinate subspace $\mathcal X_{\mathrm c}=\{X\in\mathbb R^{N\times 3}:\mathbf{1}^{\top}X=0\}$. We establish rotation equivariance of frame conditioning and give conditions under which identity-frame sampling recovers the data distribution up to global rotation.

Atom coordinates are the rows of $X\in\mathbb R^{N\times 3}$, and frame axes are the rows of $F\in SO(3)$. A rotation $R\in SO(3)$ acts by $X\mapsto XR$ and $F\mapsto FR$. The scalar atom attributes $a\in\mathbb R^{N\times p}$ are unchanged by rotations.

\begin{theorem}[Equivariance of frame conditioning]
\label{thm:lhf-equivariance}
Suppose the frame encoder is rotation equivariant wherever its frame construction is well-defined, so that
\[
F_\phi(XR,a)=F_\phi(X,a)R.
\]
Suppose also that the augmented backbone, including graph construction and frame-node updates, is rotation equivariant. Then the frame-conditioned denoiser satisfies
\[
f_\theta^{\mathrm{fc}}(XR,FR,a,t)
=
f_\theta^{\mathrm{fc}}(X,F,a,t)R.
\]
The prediction in the training objective~\eqref{eq:fcloss} uses the noisy coordinates $X_t$ and the frame extracted from the clean coordinates $X_0$. Define
\[
h_{\theta,\phi}(X_t,X_0,a,t)
=
f_\theta^{\mathrm{fc}}\bigl(X_t,F_\phi(X_0,a),a,t\bigr).
\]
Then
\[
h_{\theta,\phi}(X_tR,X_0R,a,t)=h_{\theta,\phi}(X_t,X_0,a,t)R
\]
whenever the frame at $X_0$ is well-defined. Centering makes the prediction invariant to translations of the input coordinates.
\end{theorem}

\begin{proof}
Under $X\mapsto XR$, each learned direction, written as a column, transforms by $R^\top$. Gram--Schmidt orthogonalization commutes with rotations, and the cross product satisfies
\[
(R^\top u)\times(R^\top v)=R^\top(u\times v)
\]
for every proper rotation $R$. Transposing the resulting axes and stacking them as rows gives $F_\phi(XR,a)=F_\phi(X,a)R$.

Under a joint rotation of the conformation and frame, the augmented coordinates transform as
\[
\begin{bmatrix}
XR\\
\rho FR
\end{bmatrix}
=
\begin{bmatrix}
X\\
\rho F
\end{bmatrix}R.
\]
The scalar node features are unchanged, so equivariance of the augmented backbone gives
\[
f_\theta^{\mathrm{fc}}(XR,FR,a,t)
=
f_\theta^{\mathrm{fc}}(X,F,a,t)R.
\]
Taking $X=X_t$ and $F=F_\phi(X_0,a)$ and using $F_\phi(X_0R,a)=F_\phi(X_0,a)R$ proves equivariance of the training prediction. Translation invariance follows because a conformation and any translate have the same centered coordinates.
\end{proof}

\begin{lemma}[Haar distribution of learned frames]
\label{lem:lhf-haar}
Fix atom attributes $a$. Let $\mathcal D_a$ be a rotation-invariant set of conformations on which $F_\phi(\cdot,a)$ is well-defined and rotation equivariant. Let $\lambda$ denote normalized Haar measure on $SO(3)$.

For every fixed $X\in\mathcal D_a$, if $R\sim\lambda$, then
\[
F_\phi(XR,a)\sim\lambda.
\]
Consequently, if the data distribution conditional on $a$ is rotation invariant and assigns probability 1 to $\mathcal D_a$, then
\[
F_0=F_\phi(X_0,a)\sim\lambda
\qquad\text{conditional on }a.
\]
\end{lemma}

\begin{proof}
For fixed $X$, equivariance gives $F_\phi(XR,a)=F_\phi(X,a)R$. Left invariance of Haar measure implies that this frame is Haar-distributed.

For random $X_0$, rotational invariance of its conditional distribution gives, for every fixed $R\in SO(3)$,
\[
F_\phi(X_0,a)
\overset{d}{=}
F_\phi(X_0R,a)
=
F_\phi(X_0,a)R
\qquad\text{conditional on }a.
\]
The conditional frame distribution is therefore right invariant and hence equals normalized Haar measure.
\end{proof}

\begin{proposition}[Sampling correctness]
\label{prop:lhf-sampling}
Fix atom attributes $a$. Write $\mu_a=p_{\mathrm{data}}(\cdot\mid a)$ and take $X_0\sim\mu_a$. Suppose $\mu_a(\mathcal D_a)=1$ and $X_0R\overset{d}{=}X_0$ conditional on $a$ for every $R\in SO(3)$. Let $F_0=F_\phi(X_0,a)$. Consider a forward diffusion Markov chain on a grid $0=t_0<t_1<\cdots<t_T=1$. Let $q(\cdot\mid a)$ denote the joint law of $(X_{t_0},\ldots,X_{t_T},F_0)$ conditional on $a$.

Assume that the terminal state $X_1$ has the centered Gaussian law $\gamma=\mathcal N_{\mathrm c}(0,I)$ used to initialize the sampler and is independent of $F_0$ conditional on $a$, so that
\[
q(dx_1,dF\mid a)=\gamma(dx_1)\lambda(dF).
\]
For each step $k=1,\ldots,T$, assume that the sampler's reverse transition kernel is exact, in the sense that
\[
K_{\theta,k}(dx_{t_{k-1}}\mid x_{t_k},F,a)
=
q(dx_{t_{k-1}}\mid X_{t_k}=x_{t_k},F_0=F,a)
\]
for $q$-almost every $(x_{t_k},F)$ conditional on $a$.

Draw $\widehat F\sim\lambda$ and $Y_1\sim\gamma$ independently. Keeping $\widehat F$ fixed throughout the trajectory, sample
\[
Y_{t_{k-1}}\sim K_{\theta,k}(\cdot\mid Y_{t_k},\widehat F,a),
\qquad k=T,\ldots,1.
\]
Then
\[
(Y_0,\widehat F)\overset{d}{=}(X_0,F_0)
\qquad\text{conditional on }a.
\]
In particular, $Y_0\sim\mu_a$.

Suppose additionally that the sampling kernels are rotation equivariant, so that
\[
K_{\theta,k}(AR\mid xR,FR,a)
=
K_{\theta,k}(A\mid x,F,a)
\]
for every measurable set $A$, rotation $R\in SO(3)$, state $x$, and frame $F$, where $AR=\{yR:y\in A\}$. Let $X^{(I)}$ be the output of the same sampler with the frame fixed to $I_3$. If $R\sim\lambda$ is independent of $X^{(I)}$, then
\[
X^{(I)}R\overset{d}{=}X_0
\qquad\text{conditional on }a.
\]
Consequently, for every measurable rotation-invariant observable $h$,
\[
h(X^{(I)})\overset{d}{=}h(X_0)
\qquad\text{conditional on }a.
\]
\end{proposition}

\begin{proof}
By Lemma~\ref{lem:lhf-haar}, the conditional distribution of $F_0$ is $\lambda$. The terminal assumption therefore gives $(Y_1,\widehat F)$ and $(X_1,F_0)$ the same joint distribution conditional on $a$.

Suppose $(Y_{t_k},\widehat F)$ has the same joint distribution as $(X_{t_k},F_0)$ conditional on $a$. Applying the exact reverse kernel to both pairs gives
\[
(Y_{t_{k-1}},\widehat F)\overset{d}{=}(X_{t_{k-1}},F_0)
\qquad\text{conditional on }a.
\]
Induction from $T$ down to $0$ proves the joint distribution claim. Marginalizing over the frame yields $Y_0\sim\mu_a$.

For the identity-frame claim, let $X^{(F)}$ denote the sampler output with any fixed frame $F$. Rotating an entire identity-frame trajectory by $F$ preserves its terminal law $\gamma$ by isotropy. At each reverse step, kernel equivariance gives the transition law for frame $I_3F=F$. Thus
\[
X^{(I)}F\overset{d}{=}X^{(F)}
\qquad\text{conditional on }a.
\]
Averaging over an independent $R\sim\lambda$ gives $X^{(I)}R\overset{d}{=}Y_0\overset{d}{=}X_0$ conditional on $a$. For a rotation-invariant observable $h$, $h(X^{(I)}R)=h(X^{(I)})$, which proves the final claim.
\end{proof}

\section{Linear-Time Frame Encoder}
\label{app:frame-encoder}

The encoder $(y_1,y_2)=g_\phi(X,a)$ takes centered coordinates $X\in\mathbb R^{N\times 3}$ and scalar atom attributes $a$. Write the $i$th row of $X$ as $x_i^\top$, with $x_i\in\mathbb R^3$ a column vector, and let $t_i\in\mathbb R^K$ be the one-hot element label of atom $i$ in $a$. Let $\bar x_i$ denote $x_i$ divided by the root-mean-square radius of the molecule. All sums run over the $N$ physical atoms.

\paragraph{Invariant geometric descriptors.} For each element $k$, we compute its count $n_k$, coordinate sum $p_k$, and squared-radius sum $q_k$,
\begin{equation}
 \begin{aligned}
 n_k&=\sum_j t_{jk}, & p_k&=\sum_j t_{jk}\bar x_j, &
 q_k&=\sum_j t_{jk}\|\bar x_j\|^2.
 \end{aligned}
\end{equation}
These moments give the mean squared distance from atom $i$ to the atoms of element $k$,
\begin{equation}
 \begin{aligned}
 d_{ik}
 &=\frac{\sum_j t_{jk}\|\bar x_i-\bar x_j\|^2}{\max(n_k,1)}\\
 &=\frac{n_k\|\bar x_i\|^2+q_k-2\bar x_i^\top p_k}{\max(n_k,1)}.
 \end{aligned}
 \label{eq:moments}
\end{equation}
If the molecule does not have atom element \(k\) then \(d_{ik} = 0\). We concatenate $t_i$, $\|\bar x_i\|^2$, and $d_{i1},\ldots,d_{iK}$ gives to form the invariant descriptor $h_i = (t_i, \|\bar x_i\|^2, d_{i1}, \ldots,d_{iK} )\in\mathbb R^{2K+1}$.

\paragraph{Learned directions and handed completion.}
For each atom $i$, we apply the same multilayer perceptron (MLP to its
descriptor $h_i$. The network has two hidden layers with SiLU
activations and outputs two scores, $\ell_{i1}$ and $\ell_{i2}$.
The first score determines how much atom $i$ contributes to the
direction $y_1$, and the second determines its contribution to $y_2$.
We normalize each set of scores across atoms with a softmax and take
the corresponding weighted average of the normalized coordinates:
\begin{equation}
  y_1 = \frac{\sum_i \exp(\ell_{i1})\,\bar{x}_i}
             {\sum_i \exp(\ell_{i1})},
  \qquad
  y_2 = \frac{\sum_i \exp(\ell_{i2})\,\bar{x}_i}
             {\sum_i \exp(\ell_{i2})}.
\end{equation}
The attention weights are invariant scalars, so the two directions are equivariant vectors. We construct the frame by Gram--Schmidt orthogonalization and a cross product,
\begin{equation}
 \begin{gathered}
 z_1=\frac{y_1}{\|y_1\|},\qquad
 u_2=y_2-(y_2\cdot z_1)z_1,\qquad
 z_2=\frac{u_2}{\|u_2\|},\qquad z_3=z_1\times z_2,\\
 F_\phi(X,a)=\begin{bmatrix}z_1^\top\\z_2^\top\\z_3^\top\end{bmatrix}.
 \end{gathered}
 \label{eq:lhf-row-frame}
\end{equation}
When $y_1$ and $u_2$ are nonzero, the three rows form a right-handed orthonormal basis and $F_\phi(X,a)\in SO(3)$. Under a rigid motion $x_i'=R^\top x_i+b$ with $R\in SO(3)$, centering removes $b$ and gives $X'=XR$. Each axis transforms as $z_j'=R^\top z_j$, so $F_\phi(XR,a)=F_\phi(X,a)R$. Jointly permuting the atoms and their attributes leaves the frame unchanged. During training, the three auxiliary nodes occupy the rows of $\rho F_\phi(X_0,a)$, where $X_0$ is the clean conformation. Appendix~\ref{app:lhf-degeneracy} describes how near-degenerate directions are handled numerically.

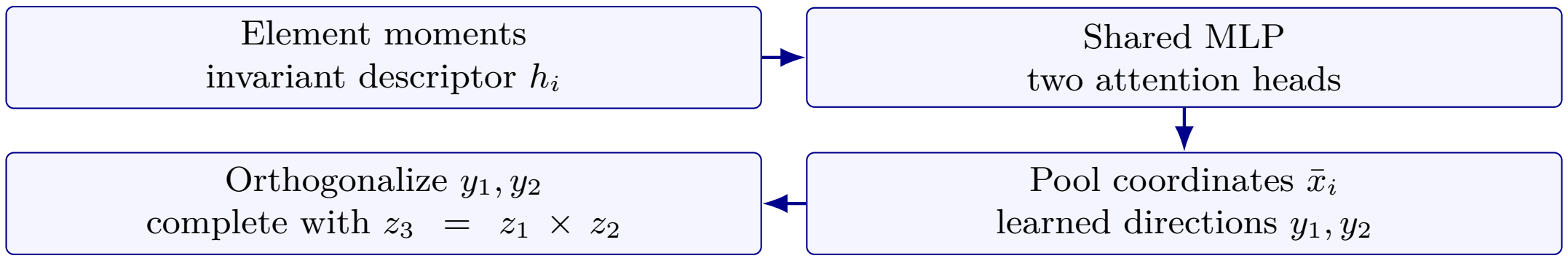
\begin{figure}[t]
\centering
\begin{tikzpicture}[
 >=Latex,node distance=4mm,
 box/.style={draw=blue!55!black,fill=blue!4,rounded corners=2pt,
 align=center,text width=0.40\columnwidth,minimum height=9mm,font=\footnotesize},
 flow/.style={->,thick,draw=blue!55!black}]
 \node[box] (feat) {Element moments\\invariant descriptor $h_i$};
 \node[box,right=of feat] (score) {Shared MLP\\two attention heads};
 \node[box,below=of score] (pool) {Pool coordinates $\bar x_i$\\learned directions $y_1,y_2$};
 \node[box,left=of pool] (frame) {Orthogonalize $y_1,y_2$\\complete with $z_3=z_1\times z_2$};
 \draw[flow] (feat)--(score);
 \draw[flow] (score)--(pool);
 \draw[flow] (pool)--(frame);
\end{tikzpicture}
\caption{The frame encoder pools normalized atom coordinates into two learned directions. The completed axes form the rows of $F_\phi(X,a)$.}
\label{fig:encoder}
\end{figure}

Moment aggregation and descriptor evaluation require $O(NK)$ work. For a fixed element vocabulary and network width, the encoder takes $O(N)$ time and storage.

\section{Frame degeneracy}
\label{app:lhf-degeneracy}

\paragraph{Nondegenerate domain.} Let $(y_1,y_2)=g_\phi(X,a)$ be the two learned directions defined in Appendix~\ref{app:frame-encoder}. The Gram Schmidt construction
\begin{equation}
 z_1=\frac{y_1}{\|y_1\|},\qquad
 u_2=y_2-(y_2\cdot z_1)z_1
\end{equation}
gives the first axis and the residual used to construct $F_\phi(X,a)$ in~\eqref{eq:lhf-row-frame}. The frame is right-handed and orthonormal when $\|y_1\|>0$ and $\|u_2\|>0$. Near-zero vectors or near-collinearity can make the frame sensitive to perturbations and learning the vectors through the denoising objective does not enforce nondegeneracy. Our deterministic $SO(3)$-valued frame arguments assume that these conditions hold almost surely under the data distribution.

\paragraph{Numerical stabilization and detection.} The MLP implementations use
\begin{equation}
 \mathcal N_\epsilon(v)
 =\frac{v}{\max\{\|v\|,\epsilon\}},\qquad \epsilon=10^{-8},
\end{equation}
to avoid division by zero. We also renormalize the cross-product axis and recompute the second axis to reduce accumulated roundoff. Let $\widetilde z_1=\mathcal N_\epsilon(y_1)$ and $\widetilde u_2=y_2-(y_2\cdot\widetilde z_1)\widetilde z_1$. We flag a frame when
\begin{equation}
 \|y_1\|<\tau\quad\text{or}\quad
 \|\widetilde u_2\|<\tau,\qquad \tau=10^{-5}.
\end{equation}

During training, we recorded no collapsed frames and no flagged frames for the GEOM-Drugs and Chignolin runs. Approximately $0.08\%$ of frames were flagged in the QM9 run for LHF-EDM. Near-symmetric molecules are a possible explanation, as a deterministic equivariant frame cannot be defined at a conformation with a nontrivial rotational stabilizer \cite{dym2024frames}. Replacing flagged frames with independent Haar frames is a possible stochastic fallback. 

\section{Hyperparameters for Chignolin}
\label{app:hyperparams-chignolin}

{Tables~\ref{tab:app_chignolin_egnn}--\ref{tab:app_chignolin_eqv3} summarize Chignolin settings. Within each backbone, variants share the backbone dimensions, optimizer, learning rate, effective batch size, and diffusion configuration. LHF adds the encoder, role channels, and auxiliary graph. Base + edges matches its added directed edge count. The tables document adaptations of the original backbones for coordinate diffusion}
\section{Training LHF for molecular generation}

The linear-time frame encoder in Appendix~\ref{app:frame-encoder}
applies the same multilayer perceptron (MLP) to each atom. We write
its dimensions as $[2K+1,H,H,2]$. The input contains $K$ element-label
entries, one squared radius, and $K$ mean squared distances, one per
element type in the encoder vocabulary. The two hidden layers each
have width $H$. The two outputs are scores that weight each atom's
contribution to the two learned frame directions. All molecular
generation runs use a frame radius of $\rho=2$.

\subsection{LHF-JODO QM9}

We use the EDM split~\cite{edm} of 100,000 training, 17,748 validation,
and 13,083 test molecules. The JODO transformer has eight blocks of
width 256. The frame encoder uses seven element channels, giving MLP
dimensions $[15,64,64,2]$ and 5,314 parameters. We train with batch
size 64 on one L40S GPU and a budget of 1.5 million optimizer updates.
Table~\ref{tab:lhf-qm9} uses the exponential moving average (EMA)
checkpoint from epoch 400.

\subsection{LHF-JODO GEOM-Drugs}

Following JODO~\cite{huang2023learningjoint2d}, we retain the
lowest-energy conformer of each molecule in GEOM-Drugs~\cite{geom}.
The JODO transformer has ten blocks of width 384. The frame encoder
uses 16 element channels, giving MLP dimensions $[33,64,64,2]$ and
6,466 parameters. We train with batch size 16 on one H200 GPU.
Table~\ref{tab:lhf-drugs} uses the epoch-75 EMA checkpoint.

\subsection{LHF-EDM QM9}

We use the same QM9 split and $[15,64,64,2]$ frame encoder as LHF-JODO.
The EDM denoiser is a nine-layer EGNN of width 256, trained with batch
size 64 on one L40S GPU. A full epoch is one shuffled pass over the
training set (1,563 optimizer updates). Table~\ref{tab:lhf-qm9} uses
the EMA checkpoint labeled epoch 1,240, after 1,939,203 updates.

\subsection{LHF-EDM GEOM-Drugs}

We use the EDM preprocessing of GEOM-Drugs~\cite{edm,geom}, retaining
up to 30 low-energy conformers per molecule. The denoiser is a
four-layer EGNN of width 256, trained with batch size 64 on one H200
GPU. For this experiment, the frame encoder is a five-layer
multichannel EGNN with 64 scalar features and eight vector channels.
It produces two learned directions that are converted into a frame
as in Appendix~\ref{app:frame-encoder}. Table~\ref{tab:lhf-drugs}
uses the EMA checkpoint labeled epoch 15.

\section{Chignolin evaluations}
\label{app:lhf-chignolin-evaluations}

We evaluate CLN025 (YYDPETGTWY), a ten-residue variant of Chignolin
with 93 heavy atoms. We assess homochirality from the L or D configuration of the nine non-glycine residues. We evaluate validity across all residues. 

The original trajectory contains all-L conformations. Within each of
the training, validation, and test sets, we randomly select 30\% of
the conformations and replace each with its whole-peptide reflection.
Reflecting the entire peptide converts an all-L conformation into its
all-D enantiomer. Each conformation retains its original split
assignment, giving each set a non-racemic L:D enantiomeric ratio
of $70{:}30$. Let $x^{(r)}=(x_i^{(r)})_{i=1}^{93}$ denote generated conformation $r$, 
and let $N$ be the number of generated conformations. 
\paragraph{Normalized chiral volumes.}
To assign an L or D configuration to each of the nine non-glycine
residues of Chignolin, we use three bonds from the residue's
$\alpha$-carbon. In order, these bonds point from $C_\alpha$ to the
backbone nitrogen ($N$), the carbonyl carbon ($C$), and the side-chain
$\beta$-carbon ($C_\beta$).

For a central atom $c$ at position $x_c$, let $u_j$ denote the
normalized bond vector pointing from $c$ to a neighboring atom $j$.
The normalized signed volume spanned by three such vectors is
\begin{equation} 
\label{eq:lhf-chig-volume}
u_j=\frac{x_j-x_c}{\max(\|x_j-x_c\|_2,10^{-12})},
\qquad
V_c(X)=
\det\begin{bmatrix}
u_{j_1}^{\top}\\
u_{j_2}^{\top}\\
u_{j_3}^{\top}
\end{bmatrix}.
\end{equation}
For residue $s$, we write $V_s(X)$ for the volume obtained with
$c=C_\alpha$ and $(j_1,j_2,j_3)=(N,C,C_\beta)$. We use the same
order in every conformation because exchanging two vectors reverses
the sign of the determinant.

\paragraph{Assigning L and D configurations.}
Reflection reverses the sign of $V_s(X)$. To determine which sign
corresponds to L for residue $s$, we compute its volume in the first
10,000 unreflected training conformations, all of which are L at
that residue. Let $\eta_s$ be the sign of the median of these volumes.
For a generated conformation $X$, we define
\begin{equation}
\chi_s(X)=\operatorname{sign}\!\bigl(\eta_s V_s(X)\bigr).
\end{equation}
Thus $\chi_s(X)=+1$ means that residue $s$ matches its L reference,
and $\chi_s(X)=-1$ means that it has the D configuration.

We use the magnitude of the volume to determine whether the assignment
is well defined. If $|V_s(X)|$ is close to zero, the three bond
directions are nearly coplanar, and a small change in coordinates can
reverse the sign, making the volume unstable. The indicator $I_{\mathrm{rel}}(X)$ records whether
we can assign a configuration to every residue
\begin{equation}
I_{\mathrm{rel}}(X)=
\begin{cases}
1, & \text{if all coordinates are finite and }
     \min_{1\leq s\leq 9}|V_s(X)|>0.15,\\
0, & \text{otherwise.}
\end{cases}
\end{equation}

\paragraph{Homochirality and enantiomeric ratio.}
A conformation is homochiral if all nine residues have well-defined
configurations and are either all L or all D. 

Let $C_+(X)$ equal one when $I_{\mathrm{rel}}(X)=1$ and all nine
labels $\chi_s(X)$ are $+1$, and zero otherwise. Define $C_-(X)$
analogously for nine labels of $-1$. The homochiral fraction is the
fraction of all generated conformations for which
$C(X)=C_+(X)+C_-(X)=1$. Among these homochiral conformations, we
report the percentages that are all L and all D. These percentages
estimate the L:D enantiomeric ratio, which we compare with the
non-racemic training ratio of $70{:}30$.

\paragraph{Geometric validity.}
We report the percentage of all generated Chignolin conformations that pass
every check below. All coordinates must be finite. Each of the 98 bond lengths
must differ from its native training median by less than \(0.2\)~\AA{}, and
each of the 136 bond angles must differ from its native training median by
less than \(25^\circ\).

We count a steric clash when two atoms separated by at least three bonds lie
closer than 75\% of the sum of their RDKit van der Waals radii. A valid
conformation must contain no such clashes. For each tyrosine or tryptophan
aromatic ring and each specified peptide group, every atom must lie less
than \(0.2\)~\AA{} from the group's best-fit plane.

Finally, the absolute normalized chiral volume must exceed \(0.15\) at all
nine \(\mathrm{C}_\alpha\) stereocenters and at both threonine
\(\mathrm{C}_\beta\) stereocenters. Within each threonine, the
\(\mathrm{C}_\alpha\) and \(\mathrm{C}_\beta\) configurations must either both
match their native configurations or both be inverted. We assess coordination
across residues separately.

\paragraph{{L fraction among homochiral samples.}}
Among all homochiral samples, we report the L:D ratio and compare it with the target 70:30 
mixture. 

\section{QM9 and GEOM-Drugs evaluations}
\label{app:lhf-molecular-evaluations}

We report atom stability, molecule stability, chemical validity, valid-and-connected fraction (V\&C), valid-and-unique fraction (V\&U), bond-length, bond-angle, and dihedral-angle distribution discrepancies. We use the generated $M=10{,}000$ molecules without filtering. 

\paragraph{Generated and coordinate-inferred graphs.}
We follow the JODO evaluation protocol~\cite{huang2023learningjoint2d}
for atom stability, molecule stability, and chemical validity on QM9 and
GEOM-Drugs. For JODO and LHF-JODO, we compute these metrics twice.
The first evaluation uses the bonds and formal charges predicted by the
model. The second infers bonds from atom types and interatomic distances
using the evaluator's dataset-specific thresholds and assigns zero formal
charge to every atom. For EDM and LHF-EDM, we use the coordinate-inferred
graph.

\paragraph{Atom and molecule stability.}
Following JODO~\cite{huang2023learningjoint2d}, we classify an atom
as stable if its valence is allowed for its element and formal charge.
We use the predicted formal charges for generated graphs and assign
zero formal charge to every atom in coordinate-inferred graphs.
Atom stability is the percentage of atoms across all generated
molecules that pass the valence test. Molecule stability is the
percentage of generated molecules in which every atom passes.

\paragraph{Validity, connectivity, and uniqueness.} A graph is valid when it passes RDKit sanitization and the evaluator's fragment extraction and sanitization steps. V\&C requires validity and exactly one connected component. For V\&U, we select the largest fragment of each valid graph by atom count and count distinct canonical SMILES. Validity, V\&C, and V\&U all use the total number of generated molecules as their denominator. Higher values are better.

\paragraph{Geometry MMD.}
Following JODO~\cite{huang2023learningjoint2d}, we compare generated and held-out
distributions of bond lengths, bond angles, and signed dihedral angles.
We identify bonded paths using the generated bonds for LHF-JODO and bonds
inferred from coordinates for LHF-EDM. For each of the eight predefined
types per geometry family, we compute the squared maximum mean discrepancy
using JODO's five-bandwidth Gaussian kernel and up to 20,000 observations
from each distribution. The Geometry MMD columns in Tables~\ref{tab:lhf-qm9} and~\ref{tab:lhf-drugs}
report the unweighted mean of these $\mathrm{MMD}^2$ values over types
observed in both sets. Lower values indicate closer agreement with the held-out data.

\begin{table}[p]
\centering
\caption{EGNN training hyperparameters and edge construction on Chignolin. Settings are shared by the baseline and LHF variants unless indicated.}
\label{tab:app_chignolin_egnn}
\small
\setlength{\tabcolsep}{5pt}
\renewcommand{\arraystretch}{1.08}
\begin{tabular}{@{}>{\raggedright\arraybackslash}p{0.36\linewidth}>{\raggedright\arraybackslash}p{\dimexpr0.64\linewidth-2\tabcolsep\relax}@{}}
\toprule
\textbf{Hyperparameter} & \textbf{Value} \\
\midrule
Hidden width / equivariant blocks & 256 / 6 \\
Invariant sublayers per block & 1 \\
Attention / coordinate update & Enabled / tanh \\
Aggregation / normalization factor & Mean / 1 \\
Coordinate norm constant / range & 1 / 15 \\
\midrule
\multicolumn{2}{l}{\textbf{Edge construction} (directed counts per molecule)} \\
Initial physical graph & 468 directed edges: chemical graph distance 1 or 2 \\
Additional physical edges & {Base: 0; Base + edges: 564 directed edges (282 pairs)} \\
Additional-pair selection & Increasing chemical shortest-path distance; seeded tie-breaking \\
Graph tie-breaking seed & 20261014 (baseline edge selection) \\
Physical directed edges & {Base: 468; Base + edges: 1,032; LHF: 468} \\
Total directed message edges & {Base: 468; Base + edges and LHF: 1,032; no self-loops} \\
Graph lifetime / distance cutoff & Fixed across samples and diffusion steps / none \\
Chemical edge indicators & Separate one-hop and two-hop flags \\
\midrule
\multicolumn{2}{l}{\textbf{Frame conditioning (LHF only)}} \\
Frame radius $\rho$ & 2 model units ($8\,\text{\AA}$ from the physical-atom centroid) \\
Frame-node hidden features & Scalar features update in every EGNN block. \\
Frame-node positions & Each block updates atom and frame positions. Frame displacements are discarded at readout. The next call uses the original frame. \\
Frame edges & Each atom connects to all three frame nodes, and the frame nodes connect to one another, in both directions (564 directed edges). Both chemical-hop flags are zero on these edges. \\
\midrule
\multicolumn{2}{l}{\textbf{Optimization and diffusion}} \\
Optimizer & AdamW; $\beta=(0.9,0.999)$; $\epsilon=10^{-8}$ \\
Learning rate / weight decay & $3\times10^{-4}$ (constant) / $10^{-8}$ \\
Effective batch size / seed & 32 / 42 \\
Gradient clipping & Global norm 10 \\
EMA decay at update $s$ & $\min\{0.995,(1+s)/(10+s)\}$ \\
Diffused variables / head & Physical coordinates only / velocity ($v$) \\
Training objective & Unweighted EDM L2 estimator \\
Noise schedule / precision & Polynomial-2 / $10^{-5}$ \\
Diffusion steps & 200 \\
Coordinate preprocessing & Center physical coordinates; divide by $4\,\text{\AA}$ \\
Rotation augmentation & Independent Haar $\mathrm{SO}(3)$ per example and update \\
Numerical precision & FP32; AMP and TF32 disabled \\
Checkpoint interval & 1,000 optimizer updates \\
Evaluation & 2,048 EMA samples; sampling seed 10042 \\
Checkpoint used in results table & 300k \\
\bottomrule
\end{tabular}
\end{table}

\begin{table}[p]
\centering
\caption{PaiNN and Ewald PaiNN training hyperparameters on Chignolin. Settings also apply to their LHF variants; Fourier settings apply only to Ewald PaiNN.}
\label{tab:app_chignolin_painn}
\small
\setlength{\tabcolsep}{5pt}
\renewcommand{\arraystretch}{1.08}
\begin{tabular}{@{}>{\raggedright\arraybackslash}p{0.36\linewidth}>{\raggedright\arraybackslash}p{\dimexpr0.64\linewidth-2\tabcolsep\relax}@{}}
\toprule
\textbf{Hyperparameter} & \textbf{Value} \\
\midrule
Hidden width / interaction blocks & 256 / 4 \\
Local graph & Radius graph rebuilt from noisy coordinates in $\text{\AA}$ \\
Physical graph & Radius search within $6\,\text{\AA}$ with up to 50 neighbors per atom. Each retained pair exchanges messages in both directions. \\
Global Fourier messages & Ewald PaiNN only \\
Fourier cutoff / grid spacing & $0.6 / 0.2\,\text{\AA}^{-1}$ (Ewald PaiNN only) \\
Fourier modes / radial features & 61 / 128 (Ewald PaiNN only) \\
Fourier bottleneck / extra residual blocks & 8 / 0 (Ewald PaiNN only) \\
Fourier coordinate frame (Ewald PaiNN only) & Principal axes computed by SVD of the centered, noisy physical-atom coordinates at each denoiser call. \\
Fourier node scope (when enabled) & Physical atoms only \\
Scalar residual factor & PaiNN: $1/\sqrt{2}$; Ewald PaiNN: $1/\sqrt{3}$ \\
Additional normalization & Centered scalar RMS and equivariant vector RMS \\
Normalization placement / epsilon & After message and update; 8 stages / $10^{-6}$ \\
Radial-filter / vector-head initialization gain & 0.1 / 0.01 (Xavier) \\
Distance floor & $10^{-6}\,\text{\AA}$ \\
Time conditioning & Actual EDM log-SNR; 16 sine/cosine frequencies \\
\midrule
\multicolumn{2}{l}{\textbf{Frame conditioning (LHF only)}} \\
Frame radius $\rho$ & 2 model units ($8\,\text{\AA}$ from the physical-atom centroid) \\
Frame-node hidden features & Local blocks update scalar and vector features on all nodes. The Ewald Fourier update acts on physical atoms only. \\
Frame-node positions & Fixed throughout each denoiser call and across reverse steps. \\
Frame edges & After the atom-only radius search, add all atom--frame and distinct frame--frame pairs in both directions (564 edges). The radial features vanish beyond $6\,\text{\AA}$. A separate frame-edge indicator stays active at every distance. \\
\midrule
\multicolumn{2}{l}{\textbf{Optimization and diffusion}} \\
Optimizer & AdamW; $\beta=(0.9,0.999)$; $\epsilon=10^{-8}$ \\
Learning rate / weight decay & $3\times10^{-4}$ (constant) / $10^{-8}$ \\
Effective batch size / seed & 32 / 42 \\
Gradient clipping & Global norm 10; FP64 norm reduction \\
EMA decay at update $s$ & $\min\{0.995,(1+s)/(10+s)\}$ \\
Diffused variables / head & Physical coordinates only / velocity ($v$) \\
Training objective & Unweighted EDM L2 estimator \\
Noise schedule / precision & Polynomial-2 / $10^{-5}$ \\
Diffusion steps & 200 \\
Coordinate preprocessing & Center physical coordinates; divide by $4\,\text{\AA}$ \\
Rotation augmentation & Independent Haar $\mathrm{SO}(3)$ per example and update \\
Numerical precision & FP32; AMP and TF32 disabled \\
Checkpoint interval & 1,000 optimizer updates \\
Evaluation & 2,048 EMA samples; sampling seed 10042 \\
Reported updates & 100k \\
\bottomrule
\end{tabular}
\end{table}

\begin{table}[p]
\centering
\caption{Equiformer V1 training hyperparameters on Chignolin, shared by the baseline and LHF variants unless indicated.}
\label{tab:app_chignolin_eqv1}
\small
\setlength{\tabcolsep}{5pt}
\renewcommand{\arraystretch}{1.08}
\begin{tabular}{@{}>{\raggedright\arraybackslash}p{0.36\linewidth}>{\raggedright\arraybackslash}p{\dimexpr0.64\linewidth-2\tabcolsep\relax}@{}}
\toprule
\textbf{Hyperparameter} & \textbf{Value} \\
\midrule
Equivariant attention blocks / heads & 4 / 4 \\
Hidden irreducible representations & $128\times0e+64\times1o+32\times2e$ \\
Per-head irreducible representations & $32\times0e+16\times1o+8\times2e$ \\
Maximum angular degree / backbone symmetry & $L_{\max}=2$ / $\mathrm{O}(3)$ \\
Radial basis / radial MLP & 128 trainable Gaussian functions / two width-64 layers \\
Cutoff envelope & Polynomial, exponent 5 \\
Physical graph & Radius search within $4\,\text{\AA}$ with up to 50 neighbors per atom. Each retained pair exchanges messages in both directions. \\
Normalization & Native component LayerNorm ($\epsilon=10^{-5}$) and radial MLP LayerNorm \\
Nonlinear messages / dropout & Enabled / 0 \\
Time conditioning & Actual EDM log-SNR; 16 sine/cosine frequencies; scalar MLP \\
\midrule
\multicolumn{2}{l}{\textbf{Frame conditioning (LHF only)}} \\
Frame radius $\rho$ & 2 model units ($8\,\text{\AA}$ from the physical-atom centroid) \\
Frame-node hidden features & Each attention block updates the scalar and higher-order features of the frame nodes. \\
Frame-node positions & Fixed throughout each denoiser call and across reverse steps. \\
Frame edges & After the atom-only radius search, add all atom--frame and distinct frame--frame pairs in both directions (564 edges). The radial features vanish beyond $4\,\text{\AA}$. A separate frame-edge indicator stays active at every distance. \\
\midrule
\multicolumn{2}{l}{\textbf{Optimization and diffusion}} \\
Optimizer & AdamW; $\beta=(0.9,0.999)$; $\epsilon=10^{-8}$ \\
Learning rate / weight decay & $3\times10^{-4}$ (constant) / $10^{-8}$ \\
Effective batch size / seed & 32 / 42 \\
Gradient clipping & Global norm 10 \\
EMA decay at update $s$ & $\min\{0.995,(1+s)/(10+s)\}$ \\
Diffused variables / head & Physical coordinates only / velocity ($v$) \\
Training objective & Unweighted EDM L2 estimator \\
Noise schedule / precision & Polynomial-2 / $10^{-5}$ \\
Diffusion steps & 200 \\
Coordinate preprocessing & Center physical coordinates; divide by $4\,\text{\AA}$ \\
Rotation augmentation & Independent Haar $\mathrm{SO}(3)$ per example and update \\
Numerical precision & FP32; AMP and TF32 disabled \\
Checkpoint interval & 1,000 optimizer updates \\
Evaluation & 2,048 EMA samples; sampling seed 10042 \\
Training batch size & 32 \\
Reported updates & 50k \\
Sampling batch size & 8 \\
\bottomrule
\end{tabular}
\end{table}

\begin{table}[p]
\centering
\caption{Equiformer V3 training hyperparameters on Chignolin, shared by the baseline and LHF variants unless indicated.}
\label{tab:app_chignolin_eqv3}
\small
\setlength{\tabcolsep}{5pt}
\renewcommand{\arraystretch}{1.08}
\begin{tabular}{@{}>{\raggedright\arraybackslash}p{0.36\linewidth}>{\raggedright\arraybackslash}p{\dimexpr0.64\linewidth-2\tabcolsep\relax}@{}}
\toprule
\textbf{Hyperparameter} & \textbf{Value} \\
\midrule
Blocks / spherical channels / heads & 4 / 128 / 4 \\
Angular truncation / backbone symmetry & $L_{\max}=4$, $M_{\max}=2$ / $\mathrm{SE}(3)$ \\
Attention hidden / alpha / value channels & 32 / 32 / 16 \\
FFN hidden / edge channels & 128 / 64 \\
Attention grid / FFN grid & $(14,8)$ / $(14,14)$ \\
Radial features & 64 Gaussian functions \\
Physical graph & Radius search within $4\,\text{\AA}$ with up to 50 neighbors per atom. Each retained pair exchanges messages in both directions.  \\
Edge-degree normalization & Divide by 23.395238876342773 \\
Normalization & Native merged LayerNorm and attention renormalization \\
Attention and FFN activation & SwiGLU-\(S^2\) \\
Output / dropout / reflection projection & Native direct vector head / 0 / disabled \\
Time conditioning & Actual EDM log-SNR; 16 sine/cosine frequencies; scalar channels only \\
Cutoff-envelope arithmetic & FP64 evaluation, cast to FP32 \\
\midrule
\multicolumn{2}{l}{\textbf{Frame conditioning (LHF only)}} \\
Frame radius $\rho$ & 2 model units ($8\,\text{\AA}$ from the physical-atom centroid) \\
Frame-node hidden features & Each attention block updates the spherical features of the frame nodes. \\
Frame-node positions & Fixed throughout each denoiser call and across reverse steps. \\
Frame edges & After the atom-only radius search, add all atom--frame and distinct frame--frame pairs in both directions (564 edges). The attention cutoff envelope is set to one on every frame edge. \\
\midrule
\multicolumn{2}{l}{\textbf{Optimization and diffusion}} \\
Optimizer & AdamW; $\beta=(0.9,0.999)$; $\epsilon=10^{-8}$ \\
Learning rate / weight decay & $3\times10^{-4}$ (constant) / $10^{-8}$ \\
Effective batch size / seed & 32 / 42 \\
Gradient clipping & Global norm 10 \\
EMA decay at update $s$ & $\min\{0.995,(1+s)/(10+s)\}$ \\
Diffused variables / head & Physical coordinates only / velocity ($v$) \\
Training objective & Unweighted EDM L2 estimator \\
Noise schedule / precision & Polynomial-2 / $10^{-5}$ \\
Diffusion steps & 200 \\
Coordinate preprocessing & Center physical coordinates; divide by $4\,\text{\AA}$ \\
Rotation augmentation & Independent Haar $\mathrm{SO}(3)$ per example and update \\
Numerical precision & FP32; AMP and TF32 disabled \\
Checkpoint interval & 1,000 optimizer updates \\
Evaluation & 2,048 EMA samples; sampling seed 10042 \\
Microbatch size / gradient accumulation & 4 / 8 \\
Reported updates & 50k \\
Sampling batch size & 8 \\
\bottomrule
\end{tabular}
\end{table}

\end{document}